\documentclass{article}

\usepackage[final,sglblindworkshop]{neurips_2026}
\workshoptitle{E-Values: From Statistics to ML}
\makeatletter
\renewcommand{\@noticestring}{Accepted at the NeurIPS \@neuripsyear\ workshop \emph{\@workshoptitle}.}
\makeatother

\usepackage[utf8]{inputenc}
\usepackage[T1]{fontenc}
\usepackage{amsmath,amssymb,amsthm}
\usepackage{booktabs}
\usepackage{graphicx}
\usepackage{microtype}
\usepackage{url}
\usepackage{xcolor}

\newtheorem{proposition}{Proposition}
\newtheorem{lemma}{Lemma}
\newtheorem{corollary}{Corollary}
\theoremstyle{remark}

\usepackage[
  colorlinks=true,
  linkcolor=red!70!black,
  citecolor=blue!70!black,
  urlcolor=blue!70!black,
]{hyperref}
\usepackage[capitalize,nameinlink]{cleveref}

\newcommand{\E}{\mathbb{E}}
\newcommand{\PP}{\mathbb{P}}

\title{Robust Monitoring of Changes in Sequential Bayesian Experimental Design with E-Values }

\author{%
  Nicola Branchini\\
  University of Warwick\\
  \texttt{nicola.branchini@warwick.ac.uk}
  \And
  Sara P\'erez-Vieites\\
  University of Helsinki\\
  \texttt{sara.perezvieites@helsinki.fi}
}

\begin{document}
\maketitle

\begin{abstract}
  In Sequential BED, an experimenter adaptively selects designs and collects data to learn about the underlying data-generating process (DGP). However, it is typically assumed that the DGP structure is known---for instance, a known parametric family---and that it remains fixed over long, possibly unbounded sequences of experiments. 

  We propose a hypothesis test for detecting changes in the DGP whose type-I error control is not affected by model misspecification. By exploiting recent results in randomized testing for adaptively collected data, we construct a valid test-statistic and convert it into an e-value. Thanks to the properties of e-values, we can easily provide type-I error guarantees even with an unbounded sequence of experiments. We illustrate our hypothesis test with a toy example, also investigating empirically the effect of misspecification on the power of the test.

\end{abstract}

\section{Introduction}

In sequential Bayesian experimental design (BED), an experimenter adaptively chooses designs $\Xi_t$ to maximize the expected utility of the collected observations $Y_t$, so as to efficiently learn about the underlying data-generating process (DGP) \citep{lindley1956measure,rainforth2024modern}. Most existing BED methods assume (i) that the structure of the DGP for $Y_t$ is known and (ii) it does not change over time, i.e., over sequence of experiments. These assumptions are often broken in practice, especially when running experiments over long or unbounded time horizons. While there has been a rising interest in handling model misspecification in BED \citep{catanach2023metrics,barlas2025robust,forster2025improving}, there is a lack of rigorous statistical tests with guarantees for \emph{detecting} changes in the DGP. 

In this work, we will propose an hypothesis test for detecting changes in the DGP whose type-I error control is not affected by model misspecification. %
 Hypothesis testing in BED is challenging, because observed histories are adaptively collected and therefore not exchangeable---an assumption used by many classical tests. In particular, permutation-based tests use resampled permutations of the observations, exploiting that their probabilities are uniform. We adapt the recent results of \citet{nair2026randomization} for randomized testing under adaptively collected data to the sequential BED setting: they derive valid conditional probabilities for the resampled permutations of observations under adaptive collection, which can be exploited to construct valid test statistics. While they construct randomization $p$-values, we instead show how to construct e-values \citep{vovk2019randomness,grunwald2024safe} for sequential BED, by deriving a test-statistic based on a Bayes factor. 
 While randomization $p$-values can also provide type-I control, the advantage of e-values here is, as we will see, their intepretation: they measure the \emph{magnitude} of how strongly the Bayesian model for change favors the observed order of the data, while $p$-values only measure the \emph{rank}. Further, we will address type-I error control for an unbounded sequence of experiments by simply averaging e-values, which can be done for randomization $p$-values too, but future work could use our e-values to construct more appropriate e-processes \citep{ramdas2025hypothesis}, which unlike our current construction can accumulate small evidence into significant evidence over time.

\section{Problem setup and goals}
\label{sec:problem}
\textbf{Hypothesis setup.} At time $t \in \mathbb N$, the known policy selects $\Xi_t\in\mathcal X$, after which $Y_t\in\mathcal Y$ is observed. We require $\mathcal X$ to be finite and $\mathcal Y$ to be a standard Borel space. Let $H_t=(\Xi_{1:t},Y_{1:t})$, with realization $h_t=(\xi_{1:t},y_{1:t})$. The policy is a known measurable Markov kernel, $\Xi_t\mid H_{t-1}\sim\pi(\,\cdot\mid H_{t-1})$ for $t\geq1$. Our method requires that probability mass or density can be evaluated $\pi(\xi\mid h)$.\footnote{We denote random variables with uppercase letters and their realizations with lowercase letters. We use blackboard bold for probability measures (or collections of them) and calligraphic letters for sets. The symbols $\mathbb P$ and $\mathbb E$ are reserved for probability and expectation operators.
}

Let $\mathcal P(\mathcal Y)$ be the set of Borel probability distributions on $\mathcal Y$. We write $\mathfrak F$ for the set of collections $\mathbb F=(\mathbb F_\xi:\xi\in\mathcal X)$, with a data generating distribution $\mathbb F_\xi\in\mathcal P(\mathcal Y)$ for each $\xi$.\footnote{The parenthesized superscripts label the stable, pre-change, and post-change collections. They are not powers. The subscript $\xi$ selects the observation distribution at design $\xi$. The collections in~\eqref{eq:hypotheses} are fixed but unknown.} We aim at testing:
\begin{equation}
\begin{aligned}
  H_0:\quad&\exists\,\mathbb F^{(0)}\in\mathfrak F:\quad
  Y_t\mid(H_{t-1},\Xi_t)
  \sim\mathbb F^{(0)}_{\Xi_t},\qquad t\geq1;\\
  H_1:\quad&\exists\,\tau\in\mathbb N,\
  \mathbb F^{(1)},\mathbb F^{(2)}\in\mathfrak F,
  \quad\mathbb F^{(1)}\neq\mathbb F^{(2)}:\quad
  Y_t\mid(H_{t-1},\Xi_t)
  \sim
  \begin{cases}
    \mathbb F^{(1)}_{\Xi_t}, & t\leq\tau,\\
    \mathbb F^{(2)}_{\Xi_t}, & t>\tau.
  \end{cases}
\end{aligned}
  \label{eq:hypotheses}
\end{equation}
Note the use of $\Xi_t$ instead of $\xi_t$, since $\Xi_t$ is a random variable. We require
$\mathbb F^{(1)}_\xi\neq\mathbb F^{(2)}_\xi$ at some design $\xi$
that the policy can select with positive probability both before and
after $\tau$. Otherwise, the change in data generating process may not be observable. Apart from this requirement, we impose no parametric
restriction on the observation distributions in~\eqref{eq:hypotheses}. %

\textbf{Goals.}
Our goal is to obtain type-I error control. More precisely, first, if a sample size $T$ is chosen before the experiment, the probability of rejecting $H_0$ at $T$ should be at most $\alpha$. Second, we want to be able to choose before the experiment an increasing, possibly infinite sequence of sample sizes $T_1<T_2<\cdots$. We want to bound the probability of rejecting $H_0$ at least once along this sequence to be at most $\alpha$. In particular, the bound remains valid if, at each $T_k$, we decide whether to stop using only the observations available by then: this is a form of \emph{anytime validity}, restricted to the prespecified sequence~\citep{ramdas2023gametheoretic}.

\section{Constructing a test statistic based on Bayes factors}
\label{sec:test-statistic}
To construct a statistic sensitive to a change, we compare two \emph{working} Bayesian models for, respectively, the ``stable'' (no change) and two-segment scenarios of $H_0$ and $H_1$. We set a prior $\mathbb G$ on $\mathfrak F$, that is, on the collections of distributions. In the stable scenario, we draw a single collection $\mathbb F_0\sim\mathbb G$, which is used throughout the entire history. In the two-segment scenario, we independently draw $\mathbb F_1,\mathbb F_2\sim\mathbb G$, using $\mathbb F_1$ for $t\leq\tau$ and $\mathbb F_2$ for $t>\tau$, given a split $\tau$. In the latter hypotheses, described in~\eqref{eq:hypotheses}, the observation distributions before and after $\tau$ are fixed but unknown.

Under either scenario / model, given the collection $\mathbb F$ used at time $t$, we assume that $Y_t\mid(H_{t-1},\Xi_t=\xi_t)$ has a density or mass function $f_{\mathbb F_{\xi_t}}$ we can evaluate. The marginal likelihood for a segment $a{:}b$ is
\begin{equation}
  m_{\mathbb G}(y_{a:b};\xi_{a:b})
  =\int_{\mathfrak F}\prod_{t=a}^{b}
  f_{\mathbb F_{\xi_t}}(y_t)\,\mathbb G(d\mathbb F).
  \label{eq:segment-ml}
\end{equation}
In parametric BED, $\theta\sim\mathbb G_\Theta$ indexes the collection and~\eqref{eq:segment-ml} becomes $\int_\Theta\prod_{t=a}^b p(y_t\mid\theta,\xi_t)\,\mathbb G_\Theta(d\theta)$. We allow for Bayesian nonparametric models: all we require is that the marginal likelihood can be evaluated. The models may well be misspecified, i.e., the true data generating distributions cannot be learned exactly. In that case, the marginal likelihood we compute may lead to a test statistic with worse power. As shown in \cref{sec:anytime}, we obtain type-I error control regardless of misspecification.\footnote{Formally, let $\mathcal M\subseteq\mathfrak F$ be the class of collections allowed by the working Bayesian model. In~\eqref{eq:segment-ml}, we view $\mathbb G$ as a probability measure on $\mathfrak F$ satisfying $\mathbb G(\mathcal M)=1$. Here $\mathbb F^{(0)}$ lies outside the working model when $\mathbb F^{(0)}\notin\mathcal M$.}

We set our test statistic to be a Bayes factor, i.e., the ratio of the two marginal likelihoods for the two models. As both models assign the same factor $\prod_{t=1}^T\pi(\xi_t\mid h_{t-1})$ to the joint history, they cancel out in the ratio. For a fixed $\tau$, the independence of $\mathbb F_1$ and $\mathbb F_2$ allows us to write the two-segment marginal likelihood as the product of the segment marginal likelihoods. Before observing the history, we define a probability mass function $\omega_T$ on $\{r,\ldots,T-r\}$ for the unknown $\tau$; where we choose an integer $r\geq1$ so that at least $r$ observations are left out in each segment. For $T\geq2r$, the Bayes factor is\footnote{We assume that all marginal likelihoods in~\eqref{eq:test-statistic} are finite and that its denominator is strictly positive where needed.}
\begin{equation}
  b_T(h_T)
  =\frac{
    \displaystyle\sum_{\tau=r}^{T-r}\omega_T(\tau)
    m_{\mathbb G}(y_{1:\tau};\xi_{1:\tau})
    m_{\mathbb G}(y_{\tau+1:T};\xi_{\tau+1:T})
  }{m_{\mathbb G}(y_{1:T};\xi_{1:T})},
  \label{eq:test-statistic}
\end{equation}
Thus, $b_T$ is the fixed-$T$ Bayes factor of the two-segment model against the stable model.
\section{Turning the Bayes factor into an e-value}
\label{sec:calibration}

We now normalize $b_T(H_T)$ to have mean one under every distribution allowed by $H_0$ using permutations of complete design--observation pairs, thus getting an e-value. Reordering changes the segments in~\eqref{eq:test-statistic}. Under $H_0$, the unknown observation distributions contribute the same factor to every reordered history, while the adaptive policy gives these histories different probabilities. The following lemma, adapted from \citet{nair2026randomization}, gives the probabilities needed for the normalization.

\begin{lemma}
  \label{lem:candidate-distribution}
  Fix an integer $m\geq1$. For a realized history $h_T$, let $a(h_T)=\prod_{t=1}^{T}\pi(\xi_t\mid h_{t-1})$ be the probability that the policy assigns to its designs. For any permutation $\sigma$, write $H_T^\sigma=((\Xi_{\sigma(1)},Y_{\sigma(1)}),\ldots,(\Xi_{\sigma(T)},Y_{\sigma(T)}))$. Set $H_T^{(0)}=H_T$. Draw $\sigma_1,\ldots,\sigma_m$ independently of $H_T$ and of each other, each uniformly from the permutations of $\{1,\ldots,T\}$, and set $H_T^{(i)}=H_T^{\sigma_i}$.

  To find the conditional mean used to normalize $b_T(H_T)$, we make the original history's position random after the list is fixed. This is only a tool for the proof.\footnote{The method samples only $\sigma_1,\ldots,\sigma_m$; it does not sample $\rho$.} Independently draw a uniform permutation $\rho$ of $\{0,\ldots,m\}$ and set $\widetilde H_T^{(i)}=H_T^{(\rho(i))}$. Let $\mathcal C_T=(\widetilde H_T^{(0)},\ldots,\widetilde H_T^{(m)})$ and $I=\rho^{-1}(0)$. Then $I$ is the position of the original history in this list, so $\widetilde H_T^{(I)}=H_T$. Under $H_0$,\footnote{The denominator in~\eqref{eq:weights} is positive almost surely because the list contains $H_T$ and $a(H_T)>0$ almost surely under the policy.}
  \begin{equation}
    I\mid\mathcal C_T
    \sim\operatorname{Categorical}(\widetilde W_0,\ldots,\widetilde W_m),
    \qquad
    \widetilde W_i=\frac{a(\widetilde H_T^{(i)})}
    {\sum_{j=0}^{m}a(\widetilde H_T^{(j)})}.
    \label{eq:weights}
  \end{equation}
\end{lemma}

In Appendix~\ref{app:setup}, we show that the null observation distributions contribute the same factor to every reordered history. In Appendix~\ref{app:weights}, we use this fact and Bayes' rule to derive the conditional probabilities $\widetilde W_i$ in Lemma~\ref{lem:candidate-distribution}.

Once the permutation scheme is fixed, and writing $U_T=(\sigma_1,\ldots,\sigma_m)$ for the permutations drawn, $\mathbb Q_{H_0,T}(\mathbb F^{(0)},\pi)$ denotes the joint distribution of $(H_T,U_T)$ when $H_0$ holds with observation distributions $\mathbb F^{(0)}$ and the designs follow policy $\pi$.

Given $\mathcal C_T$, Lemma~\ref{lem:candidate-distribution} gives the conditional mean of the original Bayes factor as $\sum_{i=0}^m\widetilde W_i b_T(\widetilde H_T^{(i)})$. Dividing by this mean and returning to the original labels gives
\begin{equation}
  B_i=b_T(H_T^{(i)}),\qquad
  W_i=\frac{a(H_T^{(i)})}{\sum_{j=0}^{m}a(H_T^{(j)})},
  \qquad
  E_T=\frac{B_0}{\sum_{i=0}^{m}W_iB_i}.
  \label{eq:evalue}
\end{equation}
With equal policy weights $W_i$,~\eqref{eq:evalue} becomes the permutation e-value of \citet[Theorem~4]{koning2026measuring}. Relabelling preserves the ratio, so $E_T$ has conditional mean one, given $\mathcal C_T$. Write $(\Xi_t^{(i)},Y_t^{(i)})$ for pair $t$ in $H_T^{(i)}$. Reordering the pairs leaves the stable marginal likelihood in~\eqref{eq:test-statistic} unchanged. Factoring its reciprocal out of the weighted mean in~\eqref{eq:evalue} gives
\begin{equation}
  E_T =
  \underbrace{\frac{m_{\mathbb G}(Y_{1:T};\Xi_{1:T})}
                   {m_{\mathbb G}(Y_{1:T};\Xi_{1:T})}}_{=1}
  \,\frac{\sum_{\tau=r}^{T-r}\omega_T(\tau)\,
          m_{\mathbb G}(Y_{1:\tau};\Xi_{1:\tau})\,
          m_{\mathbb G}(Y_{\tau+1:T};\Xi_{\tau+1:T})}
         {\sum_{i=0}^m W_i\sum_{\tau=r}^{T-r}\omega_T(\tau)\,
          m_{\mathbb G}(Y^{(i)}_{1:\tau};\Xi^{(i)}_{1:\tau})\,
          m_{\mathbb G}(Y^{(i)}_{\tau+1:T};\Xi^{(i)}_{\tau+1:T})}.
  \label{eq:evalue-segmented}
\end{equation}
Thus only the two-segment marginal likelihood needs to be computed for each candidate. In Appendix~\ref{app:stable-marginal-cancellation}, we derive this cancellation. The following proposition gives the type-I error control.

\begin{proposition}[\textbf{Fixed-time type-I error control}]
\label{prop:fixed}
For every $\mathbb F^{(0)}\in\mathfrak F$, under $\mathbb Q_{H_0,T}(\mathbb F^{(0)},\pi)$, suppose each $B_i$ is a measurable function of $(H_T,U_T)$ and, almost surely, $0\leq B_i<\infty$ for every $i$ and $\sum_iW_iB_i>0$. Then, for every $\alpha\in(0,1)$,
\begin{equation}
  \E_{(H_T,U_T)\sim\mathbb Q_{H_0,T}(\mathbb F^{(0)},\pi)}[E_T]=1,
  \qquad
  \PP_{(H_T,U_T)\sim\mathbb Q_{H_0,T}(\mathbb F^{(0)},\pi)}
  \!\left(E_T\geq\frac{1}{\alpha}\right)\leq\alpha.
  \label{eq:fixedvalidity}
\end{equation}
\end{proposition}

See Appendix~\ref{app:fixed-time-validity} for the proof. Let us now interpret $E_T$. A large $E_T$ tells us that our model finds much stronger evidence for a change in the observed history than it finds, on average, when we reorder the same design--observation pairs. In taking this average, we give more weight to orderings that the design policy makes more likely under $H_0$, as in~\eqref{eq:evalue}. In Appendix~\ref{app:randomization-comparison}, we compare $E_T$ with the randomization $p$-value of \citet{nair2026randomization}, which uses the weighted rank of the same Bayes factor.

\section{Combining e-values for an unbounded horizon test}
\label{sec:anytime}

Proposition~\ref{prop:fixed} controls type-I error at a single sample size, i.e., for a fixed horizon $T$. In order to extend this to a growing sample size, we 
look for a new single e-value that combines the fixed-time e-values computed so far. We propose a nonnegative weighted sum of the fixed-time e-values, with weights that sum up to a total of at most one. This transformation ensures the new quantity's mean is at most one, making it a valid e-value even in the limit of unbounded horizon.

Before the experiment, choose sample sizes $2r\leq T_1<T_2<\cdots$ and weights $\gamma_k\geq0$ with $\sum_{k\geq1}\gamma_k\leq1$. Following \citet[Proposition~7.23]{ramdas2025hypothesis}, we form the sums
\begin{equation}
  M_k=\sum_{\ell=1}^{k}\gamma_\ell E_{T_\ell},
  \qquad
  M_\infty=\sum_{\ell=1}^{\infty}\gamma_\ell E_{T_\ell}.
  \label{eq:combined}
\end{equation}
At sample size $T_k$, we compute $M_k$ and reject $H_0$ at the first $T_k$ for which $M_k\geq1/\alpha$. The infinite sum $M_\infty$ accounts for an unbounded horizon, and is used only to prove the bound in \ref{cor:anytime}. Since every term is nonnegative, $M_k$ converges to $M_\infty$ as $k \rightarrow \infty$, i.e., $M_k\uparrow M_\infty$.

For this repeated procedure, let $H_\infty=(\Xi_t,Y_t)_{t\geq1}$ and $U_\infty=(U_{T_k})_{k\geq1}$. Each $U_{T_k}$ has the fixed-time permutation distribution described earlier; draws at different sample sizes may depend. Once this joint scheme is fixed, $\mathbb Q_{H_0,\infty}(\mathbb F^{(0)},\pi)$ denotes the joint distribution of $(H_\infty,U_\infty)$ under $H_0$ with observation distributions $\mathbb F^{(0)}$ and policy $\pi$.

\begin{corollary}[\textbf{Type-I error control over a prespecified sequence}]
\label{cor:anytime}
For every $\mathbb F^{(0)}\in\mathfrak F$, if the conditions of Proposition~\ref{prop:fixed} hold at every $T_k$, then, for every $\alpha\in(0,1)$, $ \E_{(H_\infty,U_\infty)\sim\mathbb Q_{H_0,\infty}(\mathbb F^{(0)},\pi)}
  [M_\infty]\leq 1$ and 
\begin{equation}
  \PP_{(H_\infty,U_\infty)\sim\mathbb Q_{H_0,\infty}(\mathbb F^{(0)},\pi)}
  \!\left(\exists k\geq1:M_k\geq\frac{1}{\alpha}\right)
  \leq
  \PP_{(H_\infty,U_\infty)\sim\mathbb Q_{H_0,\infty}(\mathbb F^{(0)},\pi)}
  \!\left(M_\infty\geq\frac{1}{\alpha}\right)
  \leq\alpha.
  \label{eq:anytimevalidity}
\end{equation}
\end{corollary}
Proof in Appendix~\ref{app:anytimeproof}. Then,  at each $T_k$, we use the observations available so far to decide whether to continue the experiments or not. Thanks to the result above, we know that if $H_0$ is true, the probability that we ever incorrectly reject along the prespecified sequence remains at most $\alpha$.\footnote{This is the restricted form of anytime validity described in Section~\ref{sec:problem}.} We can either weight each monitoring point / check equally or if we want to keep checking indefinitely we can use \(\gamma_k=1/[k(k+1)]\), which gives earlier checks more weight.

\newpage
\section{Toy illustration, conclusions}
\label{sec:toy}

\begin{figure}[htbp]
  \centering
  \includegraphics[width=\linewidth]{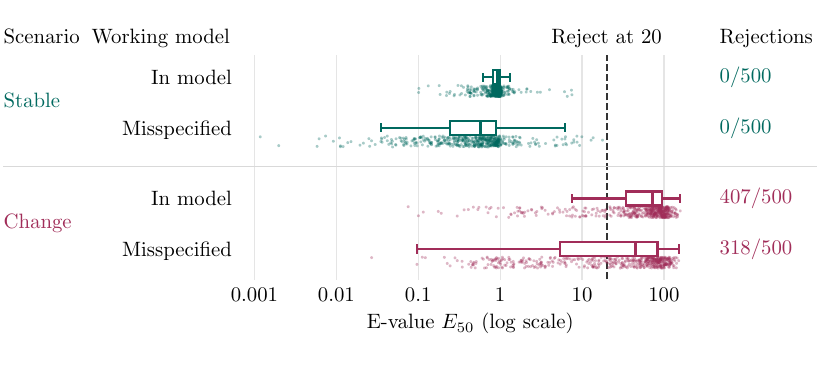}
  \caption{\textbf{Our test type-I error control can be robust to misspecification, but power can be affected.} Each dot shows the e-value $E_{50}$ from a single run with $m=99$ permutations of the history (so that the whole list including the observed history is of length $100$). In the change scenario, the distribution changes after observation 25. The dashed line marks the rejection threshold $1/\alpha=20$. Note how even in the misspecified setting, we still do not reject $H_0$ when it is true. However, the power is affected by misspecification: we reject $H_0$ less frequently when we should.}
  \label{fig:toy}
\end{figure}

In Appendix~\ref{app:toy} we give all details for a binary two-design BED problem for which we compute the policy and Bayes factor exactly.  Figure~\ref{fig:toy} shows the results. Recall that ``Stable'' means $H_0$ is true; ``in model'' means no misspecification w.r.t to the model used by BED to compute the policy and posterior. Across 500 runs in each setting, the test never rejected in either stable setting. When the distribution changed after observation 25, the test rejected in 407 runs with the model correctly specified and in 318 runs with the model misspecified. In Appendix~\ref{app:toy} we perform additional experiments to study the effect of misspecification on the power. In future work, we plan to study more theoretically the effect of misspecifcation on power, extend the method beyond finite design space $\mathcal X$, account for estimation of Bayes factors, and design e-processes to accumulate evidence over time.

\section*{Acknowledgements}
NB acknowledges support from the Engineering and Physical Sciences Research
Council [grant number EP/Y028783/1] through the Prob\_AI Hub. SPV acknowledges funding from
the Helsinki Institute for Information Technology (HIIT).
\section*{Statement on AI usage}
We used OpenAI ChatGPT and Codex for coding assistance, for finding additional relevant references and understanding them, for shortening and rewriting parts of text that we already wrote, to double-check steps of all the proofs and improve their rigour. As it should always be, the authors take responsibility for all the contents of the paper. 
\clearpage
\bibliographystyle{plainnat}
\bibliography{references}

@article{lindley1956measure,
  title   = {On a Measure of the Information Provided by an Experiment},
  author  = {Lindley, Dennis V.},
  journal = {The Annals of Mathematical Statistics},
  volume  = {27},
  number  = {4},
  pages   = {986--1005},
  year    = {1956},
  doi     = {10.1214/aoms/1177728069}
}

@inproceedings{forster2025improving,
  title={Improving robustness to model misspecification in bayesian experimental design},
  author={Forster, Alex and Ivanova, Desi R and Rainforth, Tom},
  booktitle={7th Symposium on Advances in Approximate Bayesian Inference $\{$$\backslash$textendash$\}$ Workshop Track},
  year={2025}
}

@article{ramdas2025hypothesis,
  title={Hypothesis testing with e-values},
  author={Ramdas, Aaditya and Wang, Ruodu},
  journal={Foundations and Trends{\textregistered} in Statistics},
  volume={1},
  number={1-2},
  pages={1--390},
  year={2025},
  doi={10.1561/3600000002},
  publisher={Emerald Publishing Limited}
}

@article{grunwald2024safe,
  title   = {Safe Testing},
  author  = {Gr\"unwald, Peter and de Heide, Rianne and Koolen, Wouter},
  journal = {Journal of the Royal Statistical Society Series B: Statistical Methodology},
  volume  = {86},
  number  = {5},
  pages   = {1091--1128},
  year    = {2024},
  doi     = {10.1093/jrsssb/qkae011}
}

@article{chugg2026evidence,
  title   = {E-values as Statistical Evidence: A Comparison to {Bayes} Factors, Likelihoods, and {$p$}-values},
  author  = {Chugg, Ben and Ramdas, Aaditya and Gr\"unwald, Peter},
  journal = {Synthese},
  volume  = {208},
  pages   = {130},
  year    = {2026},
  doi     = {10.1007/s11229-026-05779-4}
}

@article{rainforth2024modern,
  title   = {Modern Bayesian Experimental Design},
  author  = {Rainforth, Tom and Foster, Adam and Ivanova, Desi R. and Bickford Smith, Freddie},
  journal = {Statistical Science},
  volume  = {39},
  number  = {1},
  pages   = {100--114},
  year    = {2024},
  doi     = {10.1214/23-STS915}
}

@article{nair2026randomization,
  title   = {Randomization Tests for Adaptively Collected Data},
  author  = {Nair, Yash and Janson, Lucas},
  journal = {Journal of the American Statistical Association},
  year    = {2026},
  note    = {Published online},
  doi     = {10.1080/01621459.2026.2705554}
}

@article{koning2026measuring,
  title   = {Measuring Evidence against Exchangeability and Group Invariance with {E}-values},
  author  = {Koning, Nick W.},
  journal = {The Annals of Statistics},
  volume  = {54},
  number  = {4},
  pages   = {1843--1869},
  year    = {2026},
  doi     = {10.1214/26-AOS2627}
}

@article{vovk2020averaging,
  title   = {Combining {$p$}-values via averaging},
  author  = {Vovk, Vladimir and Wang, Ruodu},
  journal = {Biometrika},
  volume  = {107},
  number  = {4},
  pages   = {791--808},
  year    = {2020},
  doi     = {10.1093/biomet/asaa027}
}

@article{vovk2019randomness,
  title   = {Non-algorithmic theory of randomness},
  author  = {Vovk, Vladimir},
  journal = {arXiv preprint arXiv:1910.00585},
  year    = {2019},
  doi     = {10.48550/arXiv.1910.00585}
}

@article{vovk2021evalues,
  title   = {{E}-values: Calibration, Combination and Applications},
  author  = {Vovk, Vladimir and Wang, Ruodu},
  journal = {The Annals of Statistics},
  volume  = {49},
  number  = {3},
  pages   = {1736--1754},
  year    = {2021},
  doi     = {10.1214/20-AOS2020}
}

@article{ramdas2023gametheoretic,
  title   = {Game-Theoretic Statistics and Safe Anytime-Valid Inference},
  author  = {Ramdas, Aaditya and Gr\"unwald, Peter and Vovk, Vladimir and Shafer, Glenn},
  journal = {Statistical Science},
  volume  = {38},
  number  = {4},
  pages   = {576--601},
  year    = {2023},
  doi     = {10.1214/23-STS894}
}

@article{saha2026nonpartitioned,
  title   = {Non-partitioned e-Detectors for Nonparametric Sequential Change Detection},
  author  = {Saha, Aytijhya and Ramdas, Aaditya},
  journal = {arXiv preprint arXiv:2607.28322},
  year    = {2026},
  doi     = {10.48550/arXiv.2607.28322}
}

@inproceedings{catanach2023metrics,
  title={Metrics for {B}ayesian optimal experiment design under model misspecification},
  author={Catanach, Tommie A and Das, Niladri},
  booktitle={2023 62nd IEEE Conference on Decision and Control (CDC)},
  pages={7707--7714},
  year={2023},
  organization={IEEE}
}

@article{barlas2025robust,
  title={Robust experimental design via generalised {B}ayesian inference},
  author={Barlas, Yasir Zubayr and Sloman, Sabina J and Kaski, Samuel},
  journal={arXiv preprint arXiv:2511.07671},
  year={2025}
}

\clearpage 
\appendix

\section{Likelihood factorizations for adaptive histories}
\label{app:setup}

In Appendix~\ref{app:prior-collections}, we derive the Bayes factor $b_T(h_T)$ in~\eqref{eq:test-statistic} by comparing two models that use the same policy and see the same history. In Appendix~\ref{app:null-orderings}, we compare different orderings of those data under $H_0$ and show that the observation distributions contribute the same factor to each ordering. We use this result in Appendix~\ref{app:weights} to derive the permutation weights in Lemma~\ref{lem:candidate-distribution} from the policy alone.

\subsection{Deriving the Bayes factor}
\label{app:prior-collections}

To compute the Bayes factor, we need the joint density of the observed history $h_T=((\xi_1,y_1),\ldots,(\xi_T,y_T))$ under each working model. We denote this density by $q_{\mathrm{st}}(h_T)$ under the stable model and by $q_{\mathrm{seg}}(h_T)$ under the two-segment model. The contribution from the policy, which generates the designs $\xi_t$, is 
$$
  a(h_T)=\prod_{t=1}^T\pi(\xi_t\mid h_{t-1}).
$$
In the stable model, a single draw $\mathbb F_0$ from the prior $\mathbb G$ specifies the observation distributions for the whole history. Averaging the product of the observation densities over this draw gives the marginal likelihood in~\eqref{eq:segment-ml},
$$
  m_{\mathbb G}(y_{1:T};\xi_{1:T})
  =\int_{\mathfrak F}\prod_{t=1}^T f_{\mathbb F_{\xi_t}}(y_t)\,\mathbb G(d\mathbb F).
$$
To obtain the joint density $q_{\mathrm{st}}(h_T)$ of the designs \emph{and} observations, we include the policy factor $a(h_T)$. Its value is fixed by the observed history for every prior draw, so it comes outside the integral, giving
$$
  q_{\mathrm{st}}(h_T)
  =\int_{\mathfrak F} a(h_T)\prod_{t=1}^T f_{\mathbb F_{\xi_t}}(y_t)\,\mathbb G(d\mathbb F)
  =a(h_T)m_{\mathbb G}(y_{1:T};\xi_{1:T}).
$$

Now, to obtain joint density $q_{\mathrm{seg}}(h_T)$ under the two-segment model, first fix the split $\tau$. The segments use independent draws $\mathbb F_1$ and $\mathbb F_2$ from $\mathbb G$, so the prior mean of their likelihood product is the product of their marginal likelihoods. The policy still uses the full past after $\tau$. Multiplying by $a(h_T)$ and averaging over the probabilities $\omega_T(\tau)$ of different splits gives
\begin{equation}
  q_{\mathrm{seg}}(h_T)
  =a(h_T)\sum_{\tau=r}^{T-r}\omega_T(\tau)
    m_{\mathbb G}(y_{1:\tau};\xi_{1:\tau})
    m_{\mathbb G}(y_{\tau+1:T};\xi_{\tau+1:T}).
  \label{eq:working-history-factorization}
\end{equation}
We can now compare the two densities relative to their common reference measure. The policy factor $a(H_T)$ is positive almost surely, because the policy assigns positive probability to each design it selects. Therefore the Bayes factor $b_T(h_T)$ in~\eqref{eq:test-statistic} is the ratio of the two densities:
$$
  \frac{q_{\mathrm{seg}}(h_T)}{q_{\mathrm{st}}(h_T)}
  =\frac{a(h_T)}{a(h_T)}
   \frac{\displaystyle\sum_{\tau=r}^{T-r}\omega_T(\tau)
     m_{\mathbb G}(y_{1:\tau};\xi_{1:\tau})
     m_{\mathbb G}(y_{\tau+1:T};\xi_{\tau+1:T})}
        {m_{\mathbb G}(y_{1:T};\xi_{1:T})}
  = b_T(h_T).
$$

\subsection{Comparing orderings under the null hypothesis}
\label{app:null-orderings}

In \cref{app:prior-collections}, both working models used the same ordered history, so the policy factor $a(h_T)$ cancelled. To obtain the weights in Lemma~\ref{lem:candidate-distribution}, we now compare different orderings of the pairs under $H_0$ (when $H_0$ is true). We show that the known design policy determines how likely one ordering is relative to another, even when the observation distributions are unknown (Appendices~\ref{app:null-countable} and~\ref{app:null-general} respectively treat the countable and general cases).

\subsubsection{Countable observation spaces}
\label{app:null-countable}

Fix a collection of observation distributions $\mathbb F^{(0)}$ under $H_0$. Given design $\xi_t$, the observation $y_t$ has probability $\mathbb F^{(0)}_{\xi_t}(\{y_t\})$ regardless of the preceding pairs. Multiplying these probabilities and including the policy factor $a(h_T)$ gives the probability $q_0(h_T)$ that the experiment produces the ordered history $h_T$,
\begin{equation}
  q_0(h_T)=a(h_T)\prod_{t=1}^T\mathbb F^{(0)}_{\xi_t}(\{y_t\}).
  \label{eq:null-factorization}
\end{equation}
In Appendix~\ref{app:prior-collections}, we computed $q_{\mathrm{st}}(h_T)$ by averaging the probability of this same history over the prior $\mathbb G$ in the stable working model. Here we keep $\mathbb F^{(0)}$ fixed in $q_0(h_T)$ because the permutation weights must be valid for every collection allowed by $H_0$, including those outside the working model.

To compute the policy factor $a(h_T^\sigma)$, we evaluate the probability of choosing design $\xi_{\sigma(t)}$ given the first $t-1$ pairs in the reordered history, denoted by $(h_T^\sigma)_{t-1}$, and multiply over $t$.
$$
  a(h_T^\sigma)=\prod_{t=1}^T\pi\bigl(\xi_{\sigma(t)}\mid(h_T^\sigma)_{t-1}\bigr).
$$
The observation probabilities in~\eqref{eq:null-factorization} appear in a different order, but every pair contributes the same factor as before. Substituting the reordered pairs into~\eqref{eq:null-factorization} therefore gives
\begin{equation}
  \begin{aligned}
    q_0(h_T^\sigma)
    &=a(h_T^\sigma)\prod_{t=1}^T
         \mathbb F^{(0)}_{\xi_{\sigma(t)}}(\{y_{\sigma(t)}\})\\
    &=a(h_T^\sigma)\prod_{t=1}^T\mathbb F^{(0)}_{\xi_t}(\{y_t\}).
  \end{aligned}
  \label{eq:null-permutation-factorization}
\end{equation}
Thus, for this fixed collection $\mathbb F^{(0)}$, the probabilities of the different orderings are proportional to their policy factors $a(h_T^\sigma)$. If the policy assigns probability zero to a design in its new position, the whole ordering receives zero weight in~\eqref{eq:weights}.\footnote{Both working history densities vanish on such an ordering. We evaluate the score there using the marginal likelihoods in~\eqref{eq:test-statistic}, under the assumptions in Section~\ref{sec:test-statistic}.}

\subsubsection{General observation spaces}
\label{app:null-general}

General observations are a bit more involved to deal with: the probability mass in~\eqref{eq:null-factorization} can be zero for every history. To compare orderings in this case, we use densities and choose the same reference measure for the observations at every design. Since $\mathcal X$ is finite, we can use $\mu=\sum_{\xi\in\mathcal X}\mathbb F^{(0)}_\xi$. Any set of $\mu$-measure zero has probability zero at every design, so each $\mathbb F^{(0)}_\xi$ has a density $f^{(0)}_\xi=d\mathbb F^{(0)}_\xi/d\mu$.

We will use the counting measure for the design and $\mu$ for the observation at each time. With these choices the chain rule gives the joint density \(q_0(h_T)\) of the full history under \(H_0\), as
\begin{equation}
  q_0(h_T)=a(h_T)\prod_{t=1}^T f^{(0)}_{\xi_t}(y_t).
  \label{eq:null-density-factorization}
\end{equation}
Permuting the pairs preserves the product reference measure because we use the same measure at every time. Like in the discrete case, only the policy factor can change. In Appendix~\ref{app:weights}, we apply Bayes’ rule to the densities of the different orderings. The product of observation densities is the same for every ordering because each observation stays with its design. This product is positive almost surely and cancels from the ratio, giving again the weights in Lemma 1.

\section{Conditional distribution of the original-history index}
\label{app:weights}

To prove Lemma~\ref{lem:candidate-distribution}, we calculate the probability of the candidate list when position $i$ contains the original history and apply Bayes' rule. Fix the null observation distributions $\mathbb F^{(0)}$ and the policy $\pi$. Write $\mathbb Q^{\mathrm{list}}_{0,T}$ for the joint distribution of the original position $I$ and the list $\mathcal C_T$. The uniform relabelling $\rho$ gives each position probability $1/(m+1)$ before we see the list.

Suppose first that $\mathcal Y$ is countable, and fix a realized list $c_T=(\widetilde h_T^{(0)},\ldots,\widetilde h_T^{(m)})$. If $I=i$, the experiment must have produced the ordered history $\widetilde h_T^{(i)}$. Under $H_0$, the probability of producing that history is $q_0(\widetilde h_T^{(i)})$. Write $s$ for the number of distinct orderings of its pairs. A uniform permutation gives each ordering probability $1/s$, since the same number of permutations produce each ordering even when pairs repeat. The $m$ independent permutations therefore match the other entries of $c_T$ with probability $s^{-m}$, whichever entry was the original. By Bayes' rule,
$$
  \begin{aligned}
  \PP_{(I,\mathcal C_T)\sim\mathbb Q^{\mathrm{list}}_{0,T}}
  (I=i\mid\mathcal C_T=c_T)
  &=\frac{(m+1)^{-1}q_0(\widetilde h_T^{(i)})s^{-m}}
         {\sum_{j=0}^m(m+1)^{-1}q_0(\widetilde h_T^{(j)})s^{-m}}\\
  &=\frac{q_0(\widetilde h_T^{(i)})}{\sum_{j=0}^m q_0(\widetilde h_T^{(j)})}
   =\frac{a(\widetilde h_T^{(i)})}{\sum_{j=0}^m a(\widetilde h_T^{(j)})}.
  \end{aligned}
$$
By~\eqref{eq:null-permutation-factorization}, the probability of each ordering under $H_0$ equals its policy factor times the same product of observation probabilities. This common product is positive almost surely and cancels from the ratio, leaving the weights in~\eqref{eq:weights}.

For general observations, form a reference measure for lists by taking the original entry from the history reference measure in Appendix~\ref{app:null-general} and permuting its pairs as in the lemma. Given the unordered pairs, the original ordering is uniform by permutation invariance, and the other $m$ orderings are independent uniform draws from the same set. This gives the same reference measure whichever position is original. Under $H_0$, the list density given $I=i$ is therefore the null density $q_0(\widetilde h_T^{(i)})$ from~\eqref{eq:null-density-factorization}. Bayes' rule gives the same ratio, and the common product of observation densities cancels~\citep{nair2026randomization}.

\section{Proof of Proposition~\ref{prop:fixed} and related comparisons}
\label{app:fixedproof}

In Appendix~\ref{app:fixed-time-validity}, we prove the fixed-time error bound in Proposition~\ref{prop:fixed} by showing that $E_T$ has mean one under $H_0$. In Appendix~\ref{app:randomization-comparison}, we compare the rejection decisions obtained from $E_T$ and the randomization $p$-value using the same permutations. In Appendix~\ref{app:conditional-lr}, we show how the working two-segment model gives $E_T$ an interpretation as a likelihood ratio.

\subsection{Fixed-time type-I error control}
\label{app:fixed-time-validity}

The Bayes factor itself (without normalization) can have mean greater than one under $H_0$~\citep[Section~1.1]{grunwald2024safe}. To obtain an e-value, we need to normalize as 
$$
  E_T=\frac{B_0}{\sum_{i=0}^mW_iB_i}.
$$

Fix $\mathbb F^{(0)}\in\mathfrak F$, and write
$$
  \mathbb Q_{0,T}=\mathbb Q_{H_0,T}(\mathbb F^{(0)},\pi)
$$
for the joint distribution of the history $H_T$ and the sampled permutations $U_T$ under $H_0$. To compute the mean of $E_T$, we use the random permutation $\rho$ from Lemma~\ref{lem:candidate-distribution} to relabel the $m+1$ histories. As in Appendix~\ref{app:weights}, $\mathbb Q^{\mathrm{list}}_{0,T}$ denotes the joint distribution of the relabelled list $\mathcal C_T$ and the position $I=\rho^{-1}(0)$ of the original history in that list.

Consider a realization of the candidate list $\mathcal C_T$,
$$
  c_T=(\widetilde h_T^{(0)},\ldots,
  \widetilde h_T^{(m)}),
$$
and write $\widetilde w_i$ for the conditional probability that position $i$ holds the original history. By Lemma~\ref{lem:candidate-distribution}, this is 
$$
  \widetilde w_i=
  \frac{a(\widetilde h_T^{(i)})}
       {\sum_{j=0}^m a(\widetilde h_T^{(j)})}.
$$
Given $c_T$, the denominator is fixed, and the assumptions of Proposition~\ref{prop:fixed} make it finite and strictly positive almost surely. To compute the conditional mean, we average the numerator over the possible original positions $i$ with probabilities $\widetilde w_i$, giving
\begin{align}
&\E_{(I,\mathcal C_T)\sim\mathbb Q^{\mathrm{list}}_{0,T}}
\!\left[
\left.
\frac{b_T(\widetilde H_T^{(I)})}
{\sum_{j=0}^m\widetilde W_j
 b_T(\widetilde H_T^{(j)})}
\right|\mathcal C_T=c_T
\right]
\notag\\
&\qquad=
\frac{\sum_{i=0}^m\widetilde w_i
 b_T(\widetilde h_T^{(i)})}
{\sum_{j=0}^m\widetilde w_j
 b_T(\widetilde h_T^{(j)})}
=1.
\label{eq:appconditionalmean}
\end{align}
To return to the actual statistic we compute (without all the relabelling), observe that $\rho(I)=0$, so the numerator in~\eqref{eq:appconditionalmean} is $B_0$. In the denominator, $b_T(\widetilde H_T^{(i)})=B_{\rho(i)}$ and $\widetilde W_i=W_{\rho(i)}$, so relabelling only reorders the terms in $\sum_i W_iB_i$. The ratio equals $E_T$ for every $\rho$. We can therefore compute its mean under $\mathbb Q_{0,T}$ by averaging the conditional mean in~\eqref{eq:appconditionalmean} over $\mathcal C_T$ under $\mathbb Q^{\mathrm{list}}_{0,T}$. By the tower property,
\begin{align}
  \E_{(H_T,U_T)\sim\mathbb Q_{0,T}}[E_T]
  &=\E_{(I,\mathcal C_T)\sim\mathbb Q^{\mathrm{list}}_{0,T}}[E_T]\notag\\
  &=\E_{(I,\mathcal C_T)\sim\mathbb Q^{\mathrm{list}}_{0,T}}
    \!\left[
    \E_{(I,\mathcal C_T)\sim\mathbb Q^{\mathrm{list}}_{0,T}}
    [E_T\mid\mathcal C_T]\right]\notag\\
  &=\E_{(I,\mathcal C_T)\sim\mathbb Q^{\mathrm{list}}_{0,T}}[1]
  =1.
  \label{eq:appexpectation}
\end{align}

Again, since $E_T$ is nonnegative and has mean one under $H_0$ by~\eqref{eq:appexpectation}, Markov's inequality at threshold $1/\alpha$ gives
\begin{equation}
  \PP_{(H_T,U_T)\sim\mathbb Q_{0,T}}
  \!\left(E_T\geq\frac{1}{\alpha}\right)
  \leq
  \alpha\E_{(H_T,U_T)\sim\mathbb Q_{0,T}}[E_T]
  =\alpha.
  \label{eq:appmarkov}
\end{equation}
\subsection{Comparison with the randomization test}
\label{app:randomization-comparison}

For comparison, \citet{nair2026randomization} use the same conditional probabilities to form a weighted randomization $p$-value. Under the conditional distribution in Lemma~\ref{lem:candidate-distribution}, their $p$-value is the probability of a Bayes factor at least as large as the observed value. Returning to the original labels, denote this by
\begin{equation}
  p_T^{\mathrm{NJ}}
  =\sum_{i=0}^{m}W_i\mathbf 1\{B_i\geq B_0\}.
  \label{eq:apppvalue}
\end{equation}
At every index counted in $p_T^{\mathrm{NJ}}$, we have $B_i\geq B_0$ and hence $W_iB_i\geq W_iB_0$; summing over these gives the first inequality below.
\begin{equation}
  B_0 p_T^{\mathrm{NJ}}
  \leq\sum_{i:B_i\geq B_0}W_iB_i
  \leq\sum_{i=0}^{m}W_iB_i.
  \label{eq:apppvaluecomparison}
\end{equation}
Dividing by the positive denominator of $E_T$ in~\eqref{eq:evalue} gives $$E_T p_T^{\mathrm{NJ}}\leq1.$$ Position $0$ always contributes its weight $W_0$ to $p_T^{\mathrm{NJ}}$, and $W_0>0$ almost surely because $a(H_T)>0$ almost surely. Taking reciprocals of $0<W_0\leq p_T^{\mathrm{NJ}}$ therefore gives
\begin{equation}
  E_T\leq\frac{1}{p_T^{\mathrm{NJ}}}\leq\frac{1}{W_0}.
  \label{eq:appbound}
\end{equation}
Thus, whenever $E_T\geq 1/\alpha$, we also have $p_T^{\mathrm{NJ}}\leq\alpha$. At a single prespecified sample size $T$, the randomization test is therefore at least as powerful as our test when both use the same Bayes factor and the same permutations. If the observed history has weight $W_0>\alpha$, neither test can reject on that list.

E-values and randomization $p$-values use Bayes factors in different ways. The e-value $E_T$ measures the \emph{relative magnitude} of the observed Bayes factor $B_0$ by dividing it by the weighted mean across the candidate orderings~\eqref{eq:evalue}. The randomization $p$-value $p_T^{\mathrm{NJ}}$ uses only the \emph{weighted rank} of $B_0$ by summing the weights of orderings whose Bayes factors are at least as large as $B_0$~\eqref{eq:apppvalue}. The observed order can rank first, even when its Bayes factor barely exceeds those of the other orderings. Reporting \(E_T\) instead tells us how much more or less likely the working model for a change makes that order relative to \(H_0\), given the candidate orderings (see \cref{app:conditional-lr}).

\subsection{Cancellation and conditional likelihood-ratio interpretation}
\label{app:conditional-lr}

In Appendix~\ref{app:stable-marginal-cancellation}, we show that the stable marginal likelihood is the same for every ordering and therefore cancels from $E_T$. In Appendix~\ref{app:original-position-probabilities}, we use the resulting expression to interpret $E_T$. Given the candidate list, $E_T$ is the probability that the working two-segment model assigns to the original history's position divided by the probability that $H_0$ assigns to that same position.

\subsubsection{Cancellation of the stable marginal likelihood}
\label{app:stable-marginal-cancellation}

Write $N_T(h_T)$ for the two-segment marginal likelihood in the numerator of~\eqref{eq:test-statistic} and $D_T(h_T)=m_{\mathbb G}(y_{1:T};\xi_{1:T})$ for the stable marginal likelihood in its denominator. For every permutation $\sigma$ of the complete pairs,
\begin{equation}
  D_T(h_T^\sigma)
  =\int_{\mathfrak F}\prod_{t=1}^T
    f_{\mathbb F_{\xi_{\sigma(t)}}}(y_{\sigma(t)})\,
    \mathbb G(d\mathbb F)
  =D_T(h_T),
  \label{eq:stable-permutation-invariance}
\end{equation}
because the permutation merely reorders the factors inside the integral. Thus all candidates have the same stable marginal likelihood. Substituting $b_T=N_T/D_T$ into~\eqref{eq:evalue} gives
\begin{equation}
  E_T
  =\frac{N_T(H_T)/D_T(H_T)}
  {\sum_{i=0}^mW_iN_T(H_T^{(i)})/D_T(H_T)}
  =\frac{N_T(H_T)}{\sum_{i=0}^mW_iN_T(H_T^{(i)})},
  \label{eq:appstable-cancellation}
\end{equation}
where the second equality multiplies the numerator and denominator by the common positive $D_T(H_T)$. This proves~\eqref{eq:evalue-segmented} for every working model allowed in Section~\ref{sec:test-statistic}, including the nonparametric case, wherever the original statistic is defined. The prior $\mathbb G$ still determines the two-segment marginal likelihood $N_T$.

\subsubsection{Probabilities of the original position}
\label{app:original-position-probabilities}

Fix a realization $c_T=(\widetilde h_T^{(0)},\ldots,\widetilde h_T^{(m)})$ of the candidate list $\mathcal C_T$. Recall from~\eqref{eq:weights} that the realized null weights are
$$
  \widetilde w_i
  =\frac{a(\widetilde h_T^{(i)})}
  {\sum_{j=0}^m a(\widetilde h_T^{(j)})},
  \qquad i\in\{0,\ldots,m\}.
$$
We consider lists with at least one positive policy factor, so these weights are defined. We also require finite working likelihoods, a positive common $D_T$, and a positive weighted sum $\sum_{j=0}^m\widetilde w_jN_T(\widetilde h_T^{(j)})$. These are the conditions needed to evaluate the original statistic on this list. Positions with $\widetilde w_i=0$ have zero conditional probability of being original under the null.

To compare with the working two-segment model, generate a history from that model and draw the permutations $\sigma_1,\ldots,\sigma_m$ and $\rho$ as in Lemma~\ref{lem:candidate-distribution}. Let $\mathbb Q^{\mathrm{list}}_{\mathrm{seg},T}$ denote the resulting distribution of $(I,\mathcal C_T)$. Recall from~\eqref{eq:working-history-factorization} that the working history density is
$$
  q_{\mathrm{seg}}(h_T)=a(h_T)N_T(h_T).
$$
The Bayes calculation in Appendix~\ref{app:weights} applies again. Treating a different position as original leaves the uniform-permutation proposal factors unchanged.

\begin{samepage}
The history density now contributes $a(\widetilde h_T^{(i)})N_T(\widetilde h_T^{(i)})$. Thus the conditional probabilities under the working two-segment model are
\begin{equation}
  \begin{aligned}
  \widetilde v_i
  &:=\PP_{(I,\mathcal C_T)\sim\mathbb Q^{\mathrm{list}}_{\mathrm{seg},T}}
    (I=i\mid\mathcal C_T=c_T)\\
  &=\frac{a(\widetilde h_T^{(i)})N_T(\widetilde h_T^{(i)})}
  {\sum_{j=0}^m a(\widetilde h_T^{(j)})N_T(\widetilde h_T^{(j)})}\\
  &=\frac{\widetilde w_iN_T(\widetilde h_T^{(i)})}
  {\sum_{j=0}^m\widetilde w_jN_T(\widetilde h_T^{(j)})}.
  \end{aligned}
  \label{eq:segmented-index-law}
\end{equation}
\end{samepage}
The last equality divides numerator and denominator by $\sum_{j=0}^m a(\widetilde h_T^{(j)})$. For every collection $\mathbb F^{(0)}$ satisfying $H_0$, Lemma~\ref{lem:candidate-distribution} instead gives conditional probabilities $\widetilde w_i$, almost surely under its null distribution.

If position $i$ is original and $\widetilde w_i>0$, the e-value on this list is
\begin{equation}
  \frac{N_T(\widetilde h_T^{(i)})}
  {\sum_{j=0}^m\widetilde w_jN_T(\widetilde h_T^{(j)})}
  =\frac{\widetilde v_i}{\widetilde w_i}.
  \label{eq:conditional-index-lr}
\end{equation}
The left side is~\eqref{eq:appstable-cancellation} written in the relabelled positions. The right side follows by dividing~\eqref{eq:segmented-index-law} by $\widetilde w_i$. Thus, when the original position is $I=i$, the e-value $E_T$ is a likelihood ratio. Its numerator is the conditional probability $\widetilde v_i$ of that position under the working two-segment model, and its denominator is the conditional probability $\widetilde w_i$ under the null. A position with $\widetilde w_i=0$ also has $\widetilde v_i=0$, so it contributes to neither conditional distribution.

The working two-segment model can assign positive probability to histories whose stable marginal likelihood $D_T$ is zero. At such histories the Bayes factor in~\eqref{eq:test-statistic} is undefined, so the likelihood-ratio interpretation of $E_T$ applies to the candidate lists specified above.

\section{Proof of Corollary~\ref{cor:anytime}}
\label{app:anytimeproof}

Recall from~\eqref{eq:combined} that $M_k$ and $M_\infty$ are the partial and full sums of $\gamma_\ell E_{T_\ell}$ over the sample sizes $T_\ell$. These have to be chosen in advance of the experiment. The weights satisfy $\gamma_\ell\geq0$ and $\sum_{\ell\geq1}\gamma_\ell\leq1$. 

Next, fix $\mathbb F^{(0)}\in\mathfrak F$. For this section, let
$$
  \mathbb Q_{0,\infty}=\mathbb Q_{H_0,\infty}(\mathbb F^{(0)},\pi)
$$
denote the joint distribution of the full history $H_\infty$ and the permutation draws $U_\infty$. Its marginal distribution for the history $H_{T_k}$ and permutation draws $U_{T_k}$ at sample size $T_k$ is $\mathbb Q_{H_0,T_k}(\mathbb F^{(0)},\pi)$.  Since the e-value $E_{T_k}$ is a measurable function of this finite history and its permutations, taking its expectation under the full experiment distribution is the same as taking its expectation under that marginal. The corollary assumes that Proposition~\ref{prop:fixed} applies at every prespecified $T_k$, so
\begin{equation}
  E_{T_k}\geq0,
  \qquad
  \E_{(H_\infty,U_\infty)\sim\mathbb Q_{0,\infty}}[E_{T_k}]=1.
  \label{eq:appfixedtimes}
\end{equation}%
We now apply these to $M_\infty$ in~\eqref{eq:combined}: since everything here is measurable and nonnegative, we get 
\begin{equation}
  \E_{(H_\infty,U_\infty)\sim\mathbb Q_{0,\infty}}[M_\infty]
  =\sum_{k=1}^{\infty}\gamma_k
  \E_{(H_\infty,U_\infty)\sim\mathbb Q_{0,\infty}}[E_{T_k}]
  =\sum_{k=1}^{\infty}\gamma_k
  \leq1.
  \label{eq:appMinfty}
\end{equation}

Since we're dealing with nonnegative random variables, basic facts about partial sums give us 
$$
   \left\{\exists k\geq1:M_k\geq\frac{1}{\alpha}\right\}
  \subseteq
  \left\{M_\infty\geq\frac{1}{\alpha}\right\}.
$$
\begin{samepage}
Then, Markov's inequality applies at the positive threshold $1/\alpha$, giving

\begin{align}
  &\PP_{(H_\infty,U_\infty)\sim\mathbb Q_{0,\infty}}
  \!\left(\exists k\geq1:M_k\geq\frac{1}{\alpha}\right)
  \notag\\
  &\quad\leq
  \PP_{(H_\infty,U_\infty)\sim\mathbb Q_{0,\infty}}
  \!\left(M_\infty\geq\frac{1}{\alpha}\right)
  \notag\\
  &\quad\leq
  \alpha\E_{(H_\infty,U_\infty)\sim\mathbb Q_{0,\infty}}[M_\infty]
  \leq\alpha.
  \label{eq:appanytime}
\end{align}%
\end{samepage}
The last step here substitutes $\E_{(H_\infty,U_\infty)\sim\mathbb Q_{0,\infty}}[M_\infty]\leq1$ from~\eqref{eq:appMinfty}. This concludes the proof of Corollary~\ref{cor:anytime}.

\section{Toy model and computational details}
\label{app:toy}

In this example, the parameter space is $\Theta=\{0,1\}$, with prior $\mathbb G_\Theta=(\delta_0+\delta_1)/2$, i.e., giving equal probability mass to $\theta=0$ and $\theta=1$. The observation space is $\mathcal Y=\{0,1\}$, and the design space is $\mathcal X=\{A,B\}$. The success probabilities (i.e., the probabilities of observing $y=\{1\}$) are $\rho_A(\theta=0)=0.05$, $\rho_A(\theta=1)=0.50$, $\rho_B(\theta=0)=0.50$, and $\rho_B(\theta=1)=0.95$, so $\mathbb F_{\theta,\xi}(y=\{1\})=\rho_\xi(\theta)$. If the current posterior mass at $\theta=1$ is $q$, the predictive success probability at design $\xi$ is
\begin{equation}
  \bar\rho_\xi(q)=(1-q)\rho_\xi(0)+q\rho_\xi(1).
  \label{eq:apppredictivebinary}
\end{equation}
The one-step expected information gain is
\begin{equation}
  u(\xi;q)
  =h\{\bar\rho_\xi(q)\}
  -(1-q)h\{\rho_\xi(0)\}-qh\{\rho_\xi(1)\},
  \label{eq:appeig}
\end{equation}
where $h(v)=-v\log v-(1-v)\log(1-v)$. We convert these gains to design probabilities,
\begin{equation}
  s(\xi\mid q)
  =\frac{\exp\{\lambda u(\xi;q)\}}
  {\sum_{\xi'\in\mathcal X}\exp\{\lambda u(\xi';q)\}},
  \label{eq:appsoftmax}
\end{equation}
and then add uniform randomization,
\begin{equation}
  \pi(\xi\mid q)=(1-\varepsilon)s(\xi\mid q)
  +\frac{\varepsilon}{|\mathcal X|},
  \qquad \lambda=8,\quad\varepsilon=0.1.
  \label{eq:apppolicytoy}
\end{equation}
After observing $(\xi,y)$, we update $q$ by Bayes' rule:
\begin{equation}
  q^+
  =\frac{q\,\mathbb F_{1,\xi}(\{y\})}
  {(1-q)\,\mathbb F_{0,\xi}(\{y\})
   +q\,\mathbb F_{1,\xi}(\{y\})}.
  \label{eq:appupdate}
\end{equation}

For our numerical experiments, we use $T=50$, $r=5$, and the split prior
\[
  \omega_{50}(\tau)=\frac{1}{41},
  \qquad \tau\in\{5,\ldots,45\}.
\]
Every $m_{\mathbb G}$ in~\eqref{eq:test-statistic} is a sum of two likelihood products with prior weight $1/2$. Each run uses $m=99$ independently sampled pair permutations.

To vary misspecification while keeping the model and test fixed, we use the log-odds shift
\begin{equation}
  s_\xi=\log\frac{b_\xi}{1-b_\xi}
  -\log\frac{\rho_\xi(\theta=0)}{1-\rho_\xi(\theta=0)},
  \qquad
  \rho^{(a)}_\xi(\theta)
  =\frac{\rho_\xi(\theta)e^{a s_\xi}}
  {1-\rho_\xi(\theta)+\rho_\xi(\theta)e^{a s_\xi}},
  \label{eq:misspecification-path}
\end{equation}
where $(b_A,b_B)=(0.20,0.80)$ and $0\leq a\leq1$. Thus, $a=0$ gives the correct DGP, while $a=1$ maps the distribution indexed by $\theta=0$ to $(0.20,0.80)$. We apply the same design-specific log-odds shift to both values of $\theta$, so the log-odds gap between the two regimes remains fixed. Figure~\ref{fig:toy} uses $a=1/2$ for both misspecified settings. This gives $(0.103,0.667)$ for $\theta=0$ and $(0.685,0.974)$ for $\theta=1$. The stable settings use $\theta=0$ throughout. The change settings switch from $\theta=0$ to $\theta=1$ after observation $25$.

\begin{figure}[!htbp]
  \centering
  \includegraphics[width=0.56\linewidth]{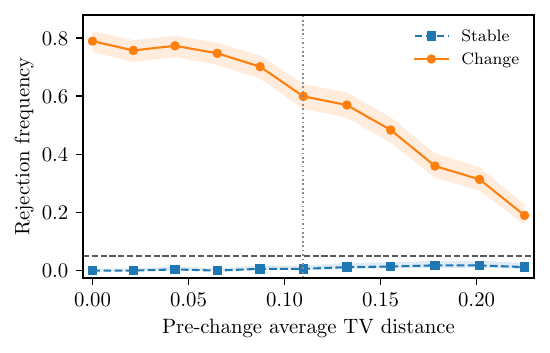}
  \caption{\textbf{Increasing misspecification eventually kills power.} Rejection frequency against pre-change average TV distance (the average TV distance before the change), with $T=50$, $m=99$, and 500 runs per point. ``Stable'' uses $\theta=0$ throughout; ``Change'' switches from $\theta=0$ to $\theta=1$ after observation 25. Both use the path in~\eqref{eq:misspecification-path}. Shading gives 95\% Wilson intervals. The vertical dotted line marks $a=1/2$, used in Figure~\ref{fig:toy}; the horizontal dashed line marks $\alpha=0.05$.}
  \label{fig:toy-sensitivity}
\end{figure}

Figure~\ref{fig:toy-sensitivity} varies $a$ from zero to one, i.e., varying the degree of misspecification from zero (the original model) to one (the fully misspecified model). To quantify the amount of misspecification, we use the total variation distance (TV) between the misspecified model and the true DGP. The DGP is a function of the design $\xi$, so we have one TV distance for each design. To summarize everything into a single number, we take the average over the two designs, as
\begin{equation}
  d(a)=\frac{1}{2}\sum_{\xi\in\{A,B\}}
  \left|\rho^{(a)}_\xi(\theta=0)-\rho_\xi(\theta=0)\right|,
  \label{eq:toy-tv}
\end{equation}
because the TV distance between two Bernoulli distributions is the absolute difference between their success probabilities. Under a change, the observed rejection frequency generally decreased as misspecification increased along this path, from $79\%$ at $a=0$ to $19\%$ at $a=1$.
Under $H_0$, the observed rejection frequency was below $0.02$ at every value of $a$ tested, with 500 independent runs per point. Proposition~\ref{prop:fixed} gives the type-I error bound for every stable distribution along this path.

\newpage
\section{Additional related works and discussion}
\label{app:related}
\cite{nair2026randomization} developed the main tools for the test that we here adapted to sequential BED: the design plays the role of their treatment, and we proposed the e-value $E_T$ in place of their randomization $p$-value $p_T^{\mathrm{NJ}}$. Both tests control type-I error at level $\alpha$. For a fixed number of planned checks, we can combine the randomization $p$-values simply by doubling their mean and capping the result at one~\citep{vovk2020averaging}. One reason for using e-values is their Bayesian interpretation, which is natural in the context of BED. For example, an e-value of four means that, among the orderings we compare, the observed order is four times as likely under the working model for a change as under stability (no change)~\eqref{eq:conditional-index-lr}. 

In future work, we would like to develop a better \emph{e-process} \citep{ramdas2025hypothesis} than our current $M_k$, which cannot currently accumulate small evidence into significant evidence over time: it can never exceed the largest e-value seen so far. We would also like to bound the time from a change to an alarm. For a change in mean, \citet[Theorem~3.3]{saha2026nonpartitioned} give an asymptotic upper bound on this delay. In BED, such a bound would also have to account for how often the policy returns to a design whose response distribution has changed.

\paragraph{Background on e-values.}
\citet{vovk2019randomness} introduced the term \emph{e-value} for a measure of evidence with roots in betting against a null hypothesis. One reason for the growing interest in e-values is that averaging them yields an e-value for the same null hypothesis, even when they are dependent~\citep{vovk2021evalues}. Their sequential counterparts, e-processes, let researchers update the evidence as data arrive and decide when to stop while controlling the probability of a false rejection~\citep{grunwald2024safe,chugg2026evidence}.

\end{document}